\documentclass[twocolumn]{article}
\usepackage{arxiv}
\usepackage[utf8]{inputenc}
\usepackage[T1]{fontenc}
\usepackage[american]{babel}
\usepackage[authoryear,round]{natbib}
\usepackage{amsmath,amssymb,graphicx,booktabs,array,calc,enumitem}
\usepackage{url,xurl}
\usepackage{xcolor}
\usepackage{microtype}
\usepackage[colorlinks=true,linkcolor=blue!50!black,citecolor=blue!50!black,urlcolor=blue!50!black]{hyperref}
\makeatletter
\providecommand{\captionof}[1]{\def\@captype{#1}\caption}
\makeatother

\renewenvironment{keywords}
  {\par\medskip\noindent{\bfseries\emph{Keywords}}\enspace\def\sep{\unskip\ $\cdot$\ \ignorespaces}\ignorespaces}
  {\par}
\title{Estimating Operator Fatigue During Manual Assembly with a State-Space Model of Wearable Eye-Tracking Signals}
\author{%
  Margaret Bowen$^{1,2}$\quad Shengbo Kang$^{3,2}$\quad Leonardo Venturoso$^{2}$\\
  \bfseries Isabella Soraruf$^{2}$\quad Christoph Huber-Huber$^{1}$\quad Marco Todescato$^{2}$\\[6pt]
  \normalfont\small $^{1}$University of Trento, Italy\qquad $^{2}$Fraunhofer Italia Research, Italy\qquad $^{3}$University of Bologna, Italy}
\date{}
\begin{document}
\twocolumn[{%
  \maketitle
  \begin{abstract}
Wearable eye tracking may help monitor operator fatigue during repetitive manual work, but estimates must generalize to people not seen during model training. Twenty-two adults completed a morning and a post-lunch assembly session while wearing an eye tracker and rated their sleepiness approximately every five minutes on the Stanford Sleepiness Scale (SSS), used as the fatigue measure. We propose a state-space model (SSM) that estimates an SSS-scaled fatigue state from relative eyelid closure and seven ocular geometry measures, each summarized over the 150~s preceding an assessment, and converts it into a probability of elevated sleepiness (SSS~$\geq4$) using the session and the elapsed time on task. Given only an SSS reference and an eye recording at the start of each session, the model achieved a pooled F1 of 0.713 and a ROC-AUC of 0.787 on participants excluded from training. This exceeded a classifier using only session and time on task (F1 0.660) and a control that started from the same SSS reference without eye data (F1 0.659), although with 22 participants these margins could not be confirmed with sufficient precision. Eyelid aperture was the main ocular contributor. In a secondary offline analysis, revealing one SSS rating approximately every 20 minutes to update the model raised F1 to 0.817, comparable to carrying forward the last revealed rating (F1 0.819). Together with the accompanying dataset of processed eye-tracking features, these results provide a basis for larger studies that combine ocular measurements with occasional self-reports and test fatigue-aware robotic assistance.
\end{abstract}

  \vspace{1.5em}
}]
{\renewcommand{\thefootnote}{}\footnotetext{ORCID iDs: M.~Bowen 0009-0005-5883-2234; S.~Kang 0009-0000-6714-3506; L.~Venturoso 0000-0001-7789-2412; I.~Soraruf 0009-0006-6714-2785; C.~Huber-Huber 0000-0002-0475-6927; M.~Todescato 0000-0003-1449-5692.}}
\section{Introduction}

Human--robot collaboration (HRC) combines human adaptability with robotic strength, precision, and repeatability to improve industrial safety and productivity. Within the human-centered vision of Industry 5.0, however, these benefits must be balanced with systems that recognize and respond to operators' physical and cognitive conditions \citep{EuropeanCommissionIndustry50}. Misalignment between operator state and cobot behavior can increase stress, impair performance, and compromise safety. Moreover, passively monitoring robot actions can exacerbate mental fatigue \citep{SotoLeonEtAl2020,WarmParasuramanMatthews2008,CapponiEtAl2024,GiallanzaEtAl2024}.

Mental fatigue is a psychobiological state associated with prolonged cognitive effort that impairs attention, decision-making, and hazard detection, increasing the risk of human error and occupational injury \citep{WongKelloway2016,KunasegaranEtAl2023,LiEtAl2020,MasiEtAl2025}. Although fatigue research has focused primarily on driving \citep{SunEtAl2024}, repetitive assembly, prolonged monitoring, and other industrial activities can similarly compromise attention \citep{SotoLeonEtAl2020}. Reliable fatigue estimation is therefore essential for adaptive workstations and HRC systems that adjust task allocation, robot speed, or assistance according to operator state.

Fatigue is a multidimensional, temporally evolving condition typically assessed through subjective ratings, behavioral performance, or physiological signals \citep{KunasegaranEtAl2023}. Electromyography (EMG), electrocardiography (ECG), and electroencephalography (EEG) provide physiological information but can be intrusive or difficult to deploy during naturalistic manual work \citep{PeternelEtAl2018,ChenEtAl2024,GervasiEtAl2025,RoelandsEtAl2022,BodalaEtAl2016}. Wearable eye tracking offers a less intrusive alternative, providing measurements of blinking, pupil diameter, gaze, fixations, saccades, and binocular geometry \citep{LiEtAl2020,GervasiEtAl2025}. Among these indicators, the percentage of eyelid closure (PERCLOS) is particularly well established for detecting drowsiness and vigilance decline, while other ocular features may provide complementary information \citep{Abe2023,LiEtAl2020,GervasiEtAl2025}.

Translating ocular measurements into reliable fatigue estimates remains challenging because of inter-participant variability and recording conditions, including headset placement, motion, missing samples, and illumination \citep{BaumannDierkes2023}. Consequently, features that are informative for one participant may not generalize to another. Static window-level classifiers introduce an additional limitation because they neglect the temporal dependence of fatigue, whose current level reflects its preceding evolution. A deployable model must therefore address both cross-participant generalization and temporal dependence.

State-space models provide a natural framework for representing fatigue as a latent process inferred from observable signals. Personalized state-space models have demonstrated the ability to capture individual differences and cumulative effects in driver fatigue \citep{WangEtAl2024}, but require sufficient labeled data for each user. Models intended for use with new participants must also accommodate differences in ocular measurements and initial fatigue level. We therefore evaluate a state-space model (SSM) that combines ocular measurements, a starting subjective rating, and protocol context to estimate fatigue over time. Its parameters are learned from training data and applied to held-out participants using individual ocular references and starting subjective ratings.

The study was conducted during repeated assembly and disassembly of a pneumatic cylinder. Participants completed morning and post-lunch sessions. Throughout this paper, fatigue denotes the general construct under study. Because the subjective measure had to be repeated every five minutes during the task, fatigue was assessed with the Stanford Sleepiness Scale (SSS; \citealp{HoddesEtAl1973}), a single-item scale that can be answered within seconds; it captures the sleepiness dimension of fatigue, and the predicted outcomes are therefore defined on SSS ratings. Fatigue-related conditions were explored through time-on-task, session timing, and an afternoon change-detection task that provided additional cognitive load.

Based on the processing and analysis of the collected data, the study makes four contributions:
\begin{enumerate}[label=\roman*.]
    \item It provides a dataset of processed eye-tracking features acquired during repeated manual assembly, labeled with SSS ratings approximately every five minutes, including eight session-referenced ocular predictors of fatigue.
    
    \item It implements a causal preprocessing and feature-normalization pipeline for wearable eye-tracking data, in which each feature uses only data recorded before the time of prediction.
    
    \item It develops the SSM, which combines an estimate of fatigue from current ocular measurements with a temporal estimate from the previous state, weighting each by its uncertainty, and converts the result into a probability of elevated sleepiness using session and time-on-task information; the SSM is evaluated on participants excluded from training.
    
    \item It evaluates the SSM with subjective feedback in a secondary offline analysis through state resets and probability-offset adaptation, while keeping the trained model components fixed.
\end{enumerate}

Together, these contributions assess the potential and limitations of wearable eye tracking for fatigue monitoring in adaptive, human-centered HRC environments.
\section{Related Work}

\subsection{Ocular indicators of fatigue}\label{ocular-indicators-of-mental-fatigue}

Eye tracking provides promising indicators of mental fatigue and declining attentiveness, with particular suitability for naturalistic environments \citep{SunEtAl2024,GervasiEtAl2025}. However, ocular features differ in their predictive value and robustness, requiring individual assessment.

The percentage of eyelid closure (PERCLOS), commonly defined as the percentage of time that the eyes are more than 80\% closed, is widely used in vigilance monitoring \citep{Abe2023}. Evidence from vigilance tasks links eyelid-closure episode duration to behavioral lapses following sleep restriction \citep{WilkinsonEtAl2013}, and PERCLOS and closure duration are prevalent in fatigue-detection research given their strong correlation with performance decline and their low false-positive rate \citep{BodalaEtAl2016}. Closure duration is an event-based measure, whereas our geometry predictors summarize the level and variability of eyelid aperture within a window.

For this reason, the present study treated eyelid closure as a key indicator of fatigue and gave it a dedicated role in the latent-state transition model. Its definition differs from conventional threshold-based PERCLOS, as specified in Section~\ref{sec:methods}, we use a continuous aperture-based closure index relative to the participant's morning reference. A continuous index was used instead of a threshold count because, within 150-s windows of active work, threshold crossings were rare (in 99\% of the evaluated windows, less than 10\% of the window exceeded 80\% closure), whereas a graded measure also reflects partial eyelid lowering; expressing it relative to each participant's morning reference reduces differences due to anatomy and headset fit.

Other ocular measures studied in fatigue research include blink rate, pupil diameter, saccades and fixations. Pupil diameter is sensitive to a wide range of psychological and physical factors, like cognitive effort or mental workload \citep{PflegingEtAl2016,Beatty1982}, shifts in visual attention, arousal and affective responses, and illumination or lighting conditions \citep{Mathot2013}. Similarly, eye movements are an integral part of human visual cognition \citep{Kowler2011}. They reflect internal cognitive states, task goals, and they are affected in - sometimes even reflexive - manners by external stimulation. It is, therefore, no surprise that features derived from pupil diameter and eye movements have been central to recent research in industrial production \citep{HaslgrueblerHuemerEtAl2019} and fatigue detection \citep{LiEtAl2020}.

Blink duration and blink rate have been validated across driving, surveillance, and manual tasks and, alongside PERCLOS, have been found to increase with extended wakefulness or reduced circadian alertness \citep{McIntireEtAl2014,BodalaEtAl2016,LiEtAl2020}. Blink metrics are generally less discriminable than PERCLOS but remain useful as complementary fatigue indicators \citep{Abe2023}. Pupil diameter serves as a proxy for cognitive effort and arousal and is also sensitive to fatigue. However, it is affected by ambient light and emotional state, requiring controlled lighting and low-pass filtering \citep{GervasiEtAl2025,PflegingEtAl2016}. Even so, pupil-based measures remain less robust in naturalistic settings because they may reflect external rather than cognitive states \citep{SunEtAl2024,McIntireEtAl2014}, so pupil diameter was treated as a secondary candidate feature.

Saccades, fixations, and gaze points were also recorded, but prior literature indicates that these metrics are more reliably associated with cognitive resource allocation and visual search strategies than with fatigue \citep{GervasiEtAl2025,SunEtAl2024}. Their higher inter-individual variability and sensitivity to task-specific strategies also complicate generalization for real-time monitoring \citep{HaslgrueblerHuemerEtAl2019,LiEtAl2020}. On the basis of this literature, PERCLOS, blink rate, blink duration, and pupil diameter were expected to be the most predictive ocular features for fatigue, with PERCLOS being the strongest. We tested this expectation in an exploratory analysis of our data (Section~\ref{sec:ocular}). PERCLOS showed the clearest fatigue sensitivity, whereas fixation and saccade metrics showed none, consistent with their link to visual search strategy and resource allocation \citep{HaslgrueblerHuemerEtAl2019,GervasiEtAl2025}.

An important finding for our feature selection is provided by \citet{TongEtAl2016}, who found reduced stability of binocular coordination during controlled visual tracking after 26~h of wakefulness. Their binocular-coordination measures quantified variability in left--right gaze-position differences. This motivates including measures of binocular alignment: our vergence measures summarize the angle between the eyes' optical axes, a quantity related to, but different from, their gaze-position differences, and form part of our \emph{ocular geometry} measures. Their findings therefore provide indirect support; they do not validate the specific measures used here.

\subsection{Experimental paradigms for inducing and measuring fatigue}\label{experimental-paradigms-for-inducing-and-measuring-fatigue}

The experimental design draws on established approaches to fatigue induction, combining repetitive tasks, change-detection, time-of-day manipulation, and prolonged time on task.

\citet{BodalaEtAl2016} introduced the Challenge-Integration Surveillance Task, which induces vigilance decrement through prolonged, low-demand monitoring followed by a brief increase in cognitive load. Based on the underload hypothesis, this approach suggests that insufficient cognitive stimulation can reduce vigilance. The present study adapted this structure to repetitive manual assembly.

In addition to the repetitive manual assembly, our study featured a change-detection task. Such tasks are widely used in the study of visual attention and working memory \citep[e.g.][]{AwhVogelOh2006}. The task's prolonged, repetitive demands were intended to add to the fatigue induced by the protocol (Section~\ref{sec:methods}).

In addition to monotonous tasks, time of day provides another means of investigating fatigue. In a controlled EEG study, \citet{NaganoKinoshitaTouyama2022} identified significant declines in neural markers of attention and arousal 40 minutes after lunch, coinciding with peak Stanford Sleepiness Scale (SSS) scores. This supports the post-lunch period as a biologically relevant window for fatigue assessment and motivates the present morning and post-lunch sessions.

The study also draws on the Time-On-Operating (TOO) design of \citet{LiEtAl2020}, who used eye tracking to assess fatigue in excavator operators during 100-minute sessions, administering NASA-TLX and SSS three times per session. The present study similarly combines subjective measures, ocular features, and prolonged task engagement, but collects subjective fatigue ratings every five minutes to obtain more densely labeled data.

\subsection{Eye tracking in industrial and human--robot collaboration settings}\label{eye-tracking-in-industrial-and-humanrobot-collaboration-settings}

Within the Industry 5.0 emphasis on worker well-being, \citet{CapponiEtAl2024} investigated how assembly complexity and cobots influence cognitive load using electrodermal activity, fixation duration, saccade amplitude, pupil diameter, and heart-rate variability. Their findings highlight the potential for cobots to adapt to operators' cognitive states, while underscoring the need to validate reliable, non-intrusive fatigue biomarkers in noisy industrial environments.

\citet{MasiEtAl2025} and \citet{GrandPellierJambon2025} further informed the experimental design through real-world industrial tasks involving HRC-assisted drilling and manual assembly. Both mapped gaze to work zones using AprilTags, enabling three-dimensional spatial localization. \citet{MasiEtAl2025} demonstrated real-time safety monitoring during tool-guided manipulation, triggering risk mitigation when gaze deviated from the expected target. This approach could be extended to fatigue-adaptive safety measures. \citet{GrandPellierJambon2025} introduced the Gaze and Actions for Intent Prediction in Assembly Tasks (GAIPAT) dataset, based on LEGO assembly, with manually annotated events timestamping participants' physical actions. The present study adapted its simple assembly paradigm and structured event annotations to develop a fatigue-labeled eye-tracking dataset.

These studies illustrate uses of gaze in dataset construction and interactive systems; the present study does not evaluate cognitive workload estimation or adaptive robot control.

\subsection{State-space and personalized models of fatigue}\label{state-space-and-personalized-models-of-fatigue}

\citet{WangEtAl2024} developed driver-specific linear Gaussian state-space models combining PERCLOS and lane-position measures to capture temporal fatigue dynamics and individual differences. However, their approach requires sufficient labeled observations for each driver and validates models within individual time series. This motivates evaluating prediction for new users without fitting a separate model to their assembly data.

\section{Methods}\label{sec:methods}

\subsection{Participants, procedure and outcome measures}
Twenty-two adults employed at Fraunhofer Italia took part in a within-participant study comprising morning and post-lunch sessions on the same day. The sample comprised nine women and thirteen men, approximately 25--60 years old, recruited by convenience sampling. Participants were asked to obtain a normal night's sleep and avoid caffeine on the study day. All provided written informed consent. The research project was approved by the \textit{Comitato etico per la sperimentazione clinica della Provincia Autonoma di Bolzano} (Ethics Committee for Clinical Trials of the Autonomous Province of Bolzano, Italy).

Participants repeatedly assembled and disassembled a pneumatic cylinder containing approximately 16 components, using two hex keys and a mounting plate (Figure~\ref{fig:pneumatic-cylinder}). The morning began with approximately 20 minutes of task instruction and practice, followed by a baseline recording in which participants looked at markers surrounding the work area. Participants then performed the assembly task for approximately 60 minutes. In the afternoon, an approximately 20-minute visual change-detection task, adapted from the PsychoPy color change-detection task of \citet{ColwellMurphyHarmer2023}, preceded a further 60-minute assembly period. On each trial, an array of colored squares was briefly presented and, after a short delay, followed by a probe array; participants indicated by key press whether the two arrays were the same or different. The task comprised five practice trials and 300 experimental trials, with a short break every 25 trials, and SSS ratings were collected at several block ends. The combination of repetitive work, time on task, and post-lunch testing was intended to induce fatigue. Because these factors always occurred together, the design cannot attribute fatigue to any one of them.

Eye movements were recorded using Pupil Labs Neon glasses and their Android companion device. The eye cameras operated at 200~Hz and the scene camera at 30~Hz. Questionnaires were presented on the experiment monitor and the change-detection task was conducted using PsychoPy~2025.2.3. Experimenters used the Neon Monitor application to timestamp task boundaries and questionnaire events. Annotations linked the recordings to the corresponding task periods and subjective assessments. No robot or adaptive assistance intervention was included.

\par\medskip\noindent\begin{minipage}{\linewidth}
\centering
\includegraphics[width=\linewidth]{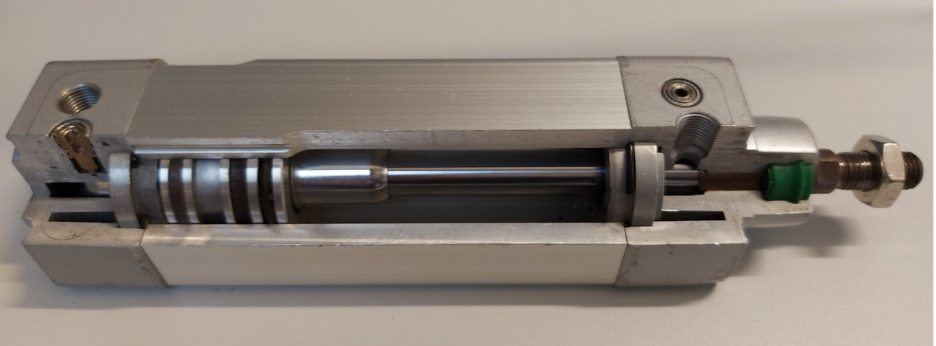}
\captionof{figure}{The pneumatic cylinder used in the manual assembly task, provided by the Smart Mini Factory Lab at the Free University of Bozen-Bolzano.}
\label{fig:pneumatic-cylinder}
\end{minipage}\par\medskip

\paragraph{Subjective outcome and starting-state information.}
Participants rated their current alertness using the seven-point Stanford Sleepiness Scale (SSS; \citealp{HoddesEtAl1973}), approximately every five minutes during assembly. SSS was the only validated fatigue-related questionnaire short enough to be repeated every five minutes with limited interruption. Ratings of 1--3 formed the lower-sleepiness class and ratings of 4--7 the elevated-sleepiness class. This boundary was retained for its scale interpretation. Continuous ratings were used to fit the state estimator, and the binary outcome was used to fit and assess the final classifier.

Each session required a starting SSS reference. The morning reference was the baseline SSS rating. The afternoon reference was the mean of up to six available ratings collected during the preceding change-detection task. Thus, this afternoon reference could be fractional and was not a single final SSS response. For participant~3's afternoon session, the unavailable change-detection reference was replaced by the first assembly SSS rating. Prediction for that sequence started at this later point, and the rating used for initialization was excluded from evaluation. These references initialized the model; they were not additional test outcomes.

NASA-TLX and background questionnaires were also collected, but their scores, demographic variables, sleep history, and caffeine information were not predictors in the model reported here. The present analysis focuses on the repeated SSS outcome.

\subsection{Ocular measurements and reference recordings}\label{sec:ocular}
The model uses eight predictors, listed in Table~\ref{tab:normalization}: relative eyelid closure and seven measures describing the current eye configuration. All eight are derived from two signals of the Neon eye-state export \citep{PupilLabsDataStreams}: the eyelid aperture of each eye, an estimate in millimeters of eyelid opening distinct from pupil diameter, and the optical-axis vector of each eye. The seven measures are the mean and standard deviation of left and right eyelid aperture, the mean and standard deviation of the angle between the eyes' optical axes (vergence), and a composite measure of variability in angles derived from the left eye's optical axis. We refer to them as \emph{ocular geometry} measures because they describe the opening and orientation of the eyes. Discrete events such as fixations and saccades were not used in the final model because, in an exploratory analysis, they showed neither a reliable change from morning to afternoon (Wilcoxon signed-rank test, $N = 22$) nor a reliable association with SSS ratings (Spearman correlation). By contrast, conventional threshold-based PERCLOS increased from morning to afternoon ($Z = 2.57$, $p = .010$, $r = .55$) and correlated with SSS ($\rho = .26$, $p < .001$). Pupil diameter was fatigue-sensitive ($p = .004$ for the morning--afternoon change) but was excluded because of multicollinearity (VIF $>$ 10). Blink measures were not retained: although mean inter-blink interval decreased as SSS increased ($\rho = -.23$, $p < .001$), blink rate and mean inter-blink interval were strongly correlated with the eyelid-aperture standard deviations within the 150-s windows (Spearman $|\rho| \approx 0.8$), so blink activity is largely represented by these measures.

Each predictor summarizes a \emph{window}: the 150~s of eye-tracking data immediately preceding an SSS assessment. This set describes typical eye opening, binocular alignment and their variability within each window. Aperture means represent the level of eye opening, while standard deviations represent its fluctuations; vergence and eye-angle variability add descriptors of eye configuration beyond closure alone. The broader evidence on eyelid movements and binocular coordination provides an indirect conceptual rationale for evaluating these candidate predictors. All seven measures were used in every model; no further feature selection was performed within the cross-validation. The primary evaluation assesses the combined model; the contribution of each measure is examined in Section~\ref{sec:per-measure}.

Optical-axis components were taken directly from the Neon export in its native scene-camera coordinate system, whose origin is the scene camera \citep{PupilLabsDataStreams}. Because the headset is fixed to the head, this frame moves with the head, so the measures describe eye orientation relative to the head and are not affected by head movements. No rotation into world coordinates was applied, as it would mix head and eye movements; vergence, the angle between two vectors expressed in the same frame, does not depend on this choice. 
For left and right optical-axis vectors $\mathbf{a}_{L}$ and $\mathbf{a}_{R}$, vergence was computed as $\arccos[\operatorname{clip}(\widehat{\mathbf{a}}_{L}^{\top}\widehat{\mathbf{a}}_{R},-1,1)]$, where $\widehat{\mathbf{a}}=\mathbf{a}/(\|\mathbf{a}\|+10^{-9})$. For the left vector $(a_x,a_y,a_z)$, eye-angle variability was the mean of the standard deviations of $\operatorname{atan2}(a_y,a_z)$, $\operatorname{atan2}(a_x,a_z)$ and $\operatorname{atan2}(a_y,a_x)$. Angles were expressed in degrees. This composite summarizes how much the direction of the left optical axis varies within the window. It does not measure ocular torsion, the rotation of the eye around its own line of sight, which cannot be recovered from a single axis vector.

Only the left axis was used because the two eyes moved largely together: the within-window standard deviation of the vergence angle had a median of 1.3$^\circ$, compared with 9.6$^\circ$ for the directional variability of the left axis. The right axis therefore carries nearly the same directional information, and differences between the eyes are captured by the vergence measures.

Each SSS assessment interrupted the assembly task, and experimenters marked the start and the end of the interruption with two annotations. The window associated with a rating ended at the first annotation, when the participant stopped working to answer; it therefore contained the 150~s of assembly immediately preceding that rating. If only one of the two annotations was recorded, that annotation was used as the window end; for the last assessment of a session, the end-of-assembly annotation could be used instead. Eye-state values were averaged within consecutive 100-ms bins (10~Hz) to establish a regular temporal grid before feature extraction. This provided a common temporal resolution across recordings, with each retained bin contributing equally to the calculation of window-level means and standard deviations. Limited interpolation filled missing bins before window means and standard deviations were calculated. Table~\ref{tab:model-settings} specifies averaging, interpolation and coverage rules. All eight predictors were computed over a complete 150-s window at the 504 evaluation endpoints, i.e.\ the 528 nominal assessments (44 sessions with 12 assessments each) minus 24 that were unavailable (Section~\ref{sec:results}). For the morning sessions of participants~1 and~2, the baseline geometry reference was unavailable; their normalized geometry measures (18 endpoints) were therefore missing and replaced by training medians (Table~\ref{tab:model-settings}). Initialization recordings used the latest available reference interval, up to 150~s.

Windows were defined only by their end time, and SSS periods inside a window were not removed. When two assessments were less than 150~s apart, or when the end of an interruption was not annotated, a window could therefore include part of a preceding SSS assessment period. The window summaries thus describe the period before each rating, which may include short interruptions where the participant completed the SSS.

The eyelid-closure measure was derived from the principle underlying percentage of eyelid closure (PERCLOS). Unlike the conventional PERCLOS, which counts the percentage of time above a closure threshold, it is a continuous closure index. For each eye $e$, the 95th percentile of valid morning-baseline aperture supplied a fixed open-eye reference $A_e$. Reference recordings and feature windows had to meet the coverage requirements in Table~\ref{tab:model-settings}. The recorded morning reference periods had a median duration of 131~s (range 75--182~s). At each 100-ms bin $\tau$, with aperture $a_e(\tau)$ and set $\mathcal{E}_\tau$ of eyes with valid data, the relative eyelid closure of a window $\mathcal{W}$ was
\begin{equation}
\begin{aligned}
\gamma(\tau)&=\operatorname{clip}\Bigl(1-\frac{1}{|\mathcal{E}_\tau|}\sum_{e\in\mathcal{E}_\tau}\frac{a_e(\tau)}{A_e},\,0,\,1\Bigr),\\
c&=\frac{1}{|\mathcal{W}|}\sum_{\tau\in\mathcal{W}}\gamma(\tau)-c_{\mathrm{ref}},
\end{aligned}
\label{eq:closure}
\end{equation}
where $\mathcal{W}$ is the set of 100-ms bins of the window with valid closure, and $|\mathcal{E}_\tau|$ and $|\mathcal{W}|$ denote the numbers of elements of these sets, so that $|\mathcal{E}_\tau|\in\{1,2\}$ and $|\mathcal{W}|\le 1500$. Because $a_e$ and $A_e$ are both in millimeters, $\gamma$ and $c$ are dimensionless. The reference $c_{\mathrm{ref}}$ is the mean of $\gamma(\tau)$ over the latest available interval of up to 150~s at the end of the morning baseline. Positive values of $c$ therefore indicate more closure than during the morning reference. Both $A_e$ and $c_{\mathrm{ref}}$ were retained unchanged for the afternoon.

Geometry references served a different purpose: they expressed each session's ocular measurements relative to the eye configuration at that session's initialization endpoint. The initialization endpoint was the end of the morning baseline recording and, in the afternoon, the end of the change-detection task. This reduced offsets associated with individual anatomy and tracker placement. The geometry reference was renewed at the afternoon initialization because the raw measures shifted between the two initialization endpoints by several times their within-session variation (median 1.1~mm for the aperture means, compared with a within-session standard deviation of about 0.3~mm), for example because of headset position or the different reference activity. Relative eyelid closure, the input that drives the change of state, kept its morning reference so that it reflects the change in eye closure across the day. 

Five measures used a difference from their reference; the two eyelid-aperture standard deviations used the logarithm of the current-to-reference ratio, with a small constant added to both values (Table~\ref{tab:model-settings}). Within a window, the aperture standard deviation is dominated by blinks (Spearman $\rho\approx0.8$ with blink rate) and therefore changes in proportion to the individual baseline, which a ratio expresses; the remaining measures are levels or angles and were expressed as differences. Table~\ref{tab:normalization} summarizes these normalizations. The afternoon geometry reference was therefore session-specific, whereas the closure reference remained the morning value.

\begin{table*}[t]
\centering
\caption{Model predictors, their source signal in the Neon eye-state export \citep{PupilLabsDataStreams}, and their normalization. All current values summarize the 150-s window preceding the update.}
\label{tab:normalization}
\small
\begin{tabular}{>{\raggedright\arraybackslash}p{0.21\textwidth}>{\raggedright\arraybackslash}p{0.22\textwidth}>{\raggedright\arraybackslash}p{0.25\textwidth}>{\raggedright\arraybackslash}p{0.22\textwidth}}
\toprule
Predictor & Source signal & Reference & Normalization \\
\midrule
\multicolumn{4}{l}{\textit{Transition input} $c_k$}\\
Relative eyelid closure & Eyelid aperture, left and right & Morning open-eye aperture and mean closure, retained for both sessions & Eq.~\eqref{eq:closure} \\
\midrule
\multicolumn{4}{l}{\textit{Geometry measures} $\mathbf{o}_k$}\\
Left aperture mean & Eyelid aperture, left & Value at session initialization & Difference \\
Right aperture mean & Eyelid aperture, right & Value at session initialization & Difference \\
Left aperture SD & Eyelid aperture, left & Value at session initialization & Log ratio \\
Right aperture SD & Eyelid aperture, right & Value at session initialization & Log ratio \\
Vergence mean & Optical axis, left and right & Value at session initialization & Difference \\
Vergence SD & Optical axis, left and right & Value at session initialization & Difference \\
Eye-angle variability & Optical axis, left & Value at session initialization & Difference \\
\bottomrule
\end{tabular}
\par\smallskip\footnotesize SD: standard deviation. Difference: current value minus reference value. Log ratio: logarithm of the current-to-reference ratio.
\end{table*}

A new participant therefore needs only an initial eye recording and SSS rating; the SSM is not refitted on that person's data. Missing-value replacements and feature-scaling statistics were learned exclusively from the training data.

\subsection{Estimating fatigue over time}
The rationale for the SSM is that current fatigue may be informed by both its recent course and the participant's present ocular measurements. The state is a continuously updated estimate of fatigue, expressed on a standardized SSS scale, where SSS values were z-scored with the mean and standard deviation of the training targets (see step 1 of the fitting procedure below).

\paragraph{Updates and windows.}\label{sec:timing}
The model is updated at discrete steps $k=0,1,2,\dots$, one per SSS assessment, i.e.\ nominally every 300~s. Step $k=0$ is the initialization at the start of a session. At each later step, the predictors are computed from the window $\mathcal{W}_k$ preceding the $k$-th assessment (Section~\ref{sec:ocular}), so that the rating at step $k$ is predicted from the eye data recorded just before it. At step $k$, $\mathbf{o}_k\in\mathbb{R}^7$ is the vector of the seven normalized geometry measures, $c_k\in\mathbb{R}$ is the relative eyelid closure of $\mathcal{W}_k$ (Eq.~\eqref{eq:closure}), $t_k$ is elapsed assembly time in minutes, and the state $x_k\in\mathbb{R}$ is a scalar. When the interval between two assessments was much longer than 300~s, intermediate steps without an SSS rating were inserted (Section~\ref{sec:evaluation}).

The 150-s window and 300-s step were chosen in a preliminary exploration of 25 window and step combinations on this cohort, in which this configuration achieved the highest pooled F1, with similar performance at neighboring settings. They were then held fixed for all analyses reported here. Because the choice was made on the same participants, without an inner cross-validation loop (nested model selection), the reported performance may slightly overestimate performance on new participants.

\begin{figure*}[t]
\centering
\includegraphics[width=\linewidth]{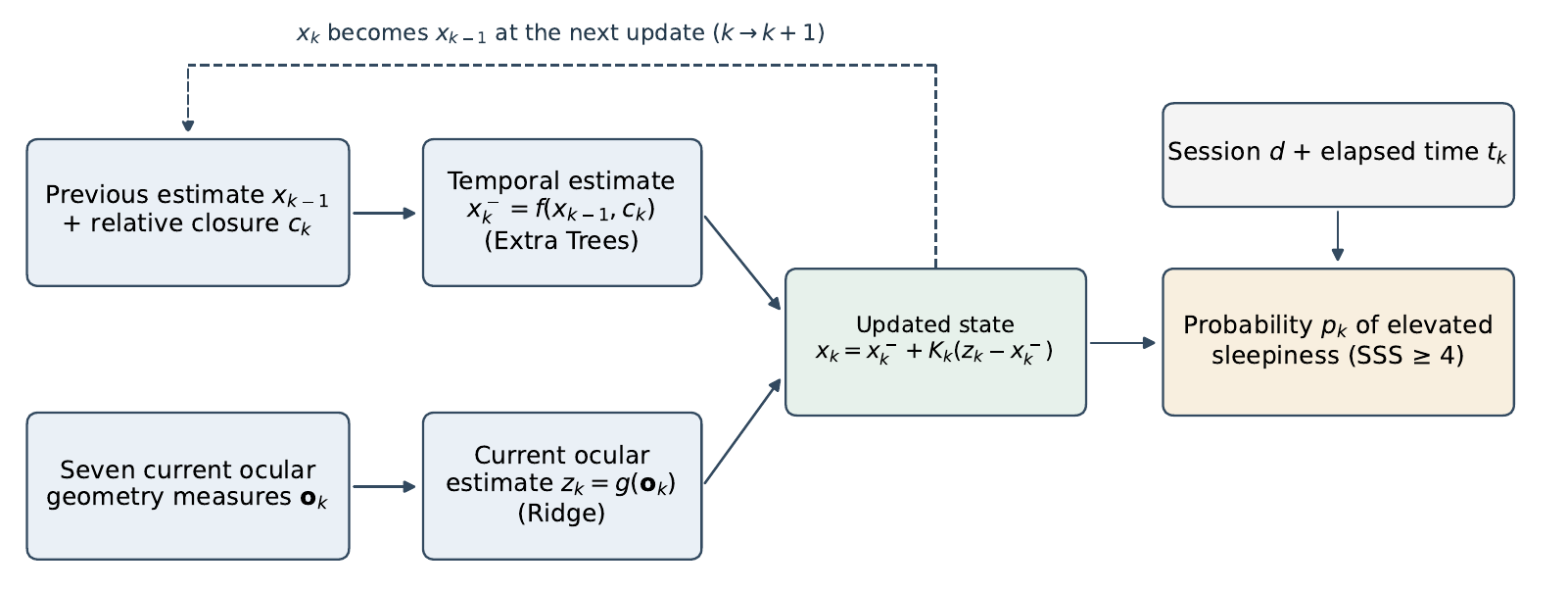}
\caption{The reference SSM. At each update $k$, the temporal estimate $x_k^-$ obtained from the previous state $x_{k-1}$ and relative eyelid closure $c_k$ is combined with the current ocular estimate $z_k$ obtained from the seven geometry measures $\mathbf{o}_k$. The updated state $x_k$ becomes the previous estimate at the next update (dashed arrow); session $d$ and elapsed time $t_k$ enter the final classification step.}
\label{fig:model-overview}
\end{figure*}

\paragraph{State-space formulation.}
The SSM is a scalar state-space model:
\begin{equation}
\begin{aligned}
x_k&=f(x_{k-1},c_k)+w_k, && w_k\sim\mathcal{N}(0,Q),\\
z_k&=x_k+v_k, && v_k\sim\mathcal{N}(0,R),
\end{aligned}
\label{eq:ssm}
\end{equation}
with the measurement
\begin{equation}
z_k=g(\mathbf{o}_k).
\label{eq:pseudo-measurement}
\end{equation}
The transition function $f$ predicts the current state from the previous state and current relative eyelid closure, which enters as an exogenous input, analogous to the control input of a linear state-space model. It is learned with Extra Trees regression \citep{GeurtsErnstWehenkel2006}, an ensemble of randomized trees that allows the transition to depend nonlinearly on its two inputs. Relative eyelid closure is used in the transition, not in the measurement, for two reasons. First, PERCLOS-type closure is an established index of drowsiness \citep{Abe2023} and, in the present data, increased steadily with time on task within sessions (median within-session Spearman correlation with elapsed time 0.64); it is therefore used as an input that drives the change of the state between updates. Second, closure is derived from the same aperture signal as two of the geometry measures; keeping it out of the measurement limits the information shared by the temporal and ocular estimates, in line with the assumption of independent errors $w_k$ and $v_k$.

The measurement $z_k$ is not the raw ocular vector but a \emph{pseudo-measurement} of the state: a Ridge regression \citep{HoerlKennard1970} $g$ maps the seven geometry measures to the standardized SSS scale, so the measurement equation in \eqref{eq:ssm} is linear with unit gain. This direct mapping from observations to state follows the discriminative Kalman filter \citep{BurkhartEtAl2020} and permits the standard scalar Kalman recursion \citep{Kalman1960}:
\begin{equation}
\begin{aligned}
x_k^- &= f(x_{k-1},c_k), \qquad P_k^- = P_{k-1}+Q,\\
K_k &= \frac{P_k^-}{P_k^-+R},\\
x_k &= x_k^-+K_k(z_k-x_k^-), \qquad P_k=(1-K_k)P_k^-.
\end{aligned}
\label{eq:kalman-style-update}
\end{equation}
Here, $x_k^-$ is the \emph{temporal estimate} (the prediction before the current eye data are used), $z_k$ is the \emph{current ocular estimate}, $P_k^-$ and $P_k$ are the state variances before and after the update, and $K_k$ is the gain. Each sequence starts with $x_0=(r_0-\mu_{\mathrm{tr}})/\sigma_{\mathrm{tr}}$ and $P_0=10^{-4}$, where $r_0$ is its starting SSS reference and $\mu_{\mathrm{tr}}$ and $\sigma_{\mathrm{tr}}$ are the mean and standard deviation of the training targets.

The noise variances $Q$ and $R$ are the variances of the training residuals of $f$ and $g$, respectively; they are estimated once per training fold and then fixed. Consequently, $P_k$ and $K_k$ do not depend on the incoming measurements: they follow a deterministic recursion from $P_0$ and converge within a few steps to a steady-state value. A gain close to one would let the current ocular estimate dominate, and a gain close to zero would make the state follow the temporal estimate. With the fitted variances the gain settled near 0.4 (median 0.40 across evaluated steps), so each update moves the state only part of the way towards the current ocular estimate, and a single noisy window cannot cause an abrupt change of the state. The formulation differs from a classical linear-Gaussian Kalman filter because $f$ is nonlinear and learned and $Q$ and $R$ are empirical residual variances; the recursion is therefore approximate and does not carry the optimality guarantees of the classical filter.

\paragraph{Classification.}
The updated state is converted into the probability of elevated sleepiness (SSS~$\geq4$) with class-balanced logistic regression. Besides the state, the classifier receives two contextual variables that describe where an assessment falls in the study protocol: the session indicator $d$, zero for morning and one for afternoon, and elapsed assembly time $t_k$, bounded below by zero. It also receives their interactions with the state:
\begin{equation}
\begin{aligned}
\mathbf{h}_k&=[x_k,d,x_kd,t_k,x_kt_k]^{\top},\\
\ell_k&=\beta_0+\boldsymbol{\beta}^{\top}\widetilde{\mathbf{h}}_k,
\qquad p_k=\frac{1}{1+\exp(-\ell_k)}.
\end{aligned}
\label{eq:classification}
\end{equation}
The interactions allow the same state value to correspond to different probabilities in the morning and afternoon, and early or late in a session. The vector $\widetilde{\mathbf{h}}_k$ is obtained from $\mathbf{h}_k$ by replacing missing values with the training data median and standardizing each element with the training data mean and standard deviation. A held-out participant is transformed with these training statistics only; none of their data enter the normalization. A probability $p_k\geq0.5$ produces an elevated-sleepiness classification. Because session and elapsed time alone may predict sleepiness, the SSM is compared with a classifier that uses only these contextual variables (Section~\ref{sec:comparators}). Balanced class weights can affect probability calibration, so the quality of the predicted probabilities was assessed with the Brier score \citep{Brier1950}.

\paragraph{Model fitting.}
All components are fitted on the pooled training data of each fold, in the following order; Table~\ref{tab:model-settings} gives the numerical settings.
\begin{enumerate}[label=\arabic*.,leftmargin=*]
\item \emph{Training targets.} Every step of a training sequence receives a continuous SSS target: the starting SSS reference at initialization, the observed rating at assessments, and a value linearly interpolated between the neighboring ratings at intermediate steps. All targets are standardized with a single mean $\mu_{\mathrm{tr}}$ and population standard deviation $\sigma_{\mathrm{tr}}$, computed over all steps of all training sequences in the fold. Standardization is therefore pooled rather than participant-specific; the same $\mu_{\mathrm{tr}}$ and $\sigma_{\mathrm{tr}}$ standardize the starting SSS reference of held-out participants.
\item \emph{Ocular regression $g$.} Each normalized geometry measure is first median-imputed and standardized with the mean and standard deviation of the training data. The standardized target is regressed on $\mathbf{o}_k$ by least squares with an L2 penalty, using all steps except initializations. $R$ is the variance of the training residuals.
\item \emph{Transition $f$.} The standardized target at step $k$ is regressed on the target at step $k-1$ and on $c_k$, using all consecutive pairs of training steps, by fitting the Extra Trees ensemble to minimize squared error. During fitting, the previous value is thus the known training target; at prediction time it is replaced by the model's own previous estimate $x_{k-1}$. $Q$ is the variance of the training residuals.
\item \emph{Classifier.} The recursion \eqref{eq:kalman-style-update} is run over the training sequences, and the logistic classifier \eqref{eq:classification} is fitted by L2-regularized maximum likelihood on the resulting states at observed assembly assessments only. No inner cross-validation is used for this step.
\end{enumerate}
No data from the held-out participants are used in any step. Figure~\ref{fig:model-overview} shows how the components form one estimator.

\subsection{Prediction sequence and participant-wise evaluation}\label{sec:evaluation}
The primary analysis evaluated subsequent ratings for participants excluded from training, after initialization. Updates followed the actual assessment sequence at nominal five-minute intervals. Candidate ocular summaries were available approximately every 10~s, but only those at the steps of the sequence were used. Unusually long assessment intervals were linked by intermediate steps, selected using the rule in Table~\ref{tab:model-settings}. The resulting sequences comprised 563 steps: 44 initializations, 504 evaluated assessments, and 15 intermediate steps. This evaluation did not produce 10-s or 1-s predictions.

For training data only, intermediate targets were linearly interpolated between neighboring observed references or ratings. For test data, intermediate states used ocular measurements and the preceding predicted state, with no interpolated or subsequent SSS supplied to the model. After initialization, all SSS ratings made during the assembly task were withheld from the primary prediction procedure and used only to score predictions. Sequences were constructed afterwards from the recorded data, using the known assessment times. This was therefore an offline evaluation: the model was not run in real time during the sessions, and its performance in a live streaming setting was not tested.

Participant-wise evaluation used five-fold cross-validation. The participants were divided once into five fixed test groups using GroupKFold, without shuffling and without using SSS outcome values or outcome stratification. Each fold held out one group for testing and trained on the remaining four. The same folds were used for all models compared in this study (Section~\ref{sec:comparators}). All data from a participant, including both sessions, were assigned to the same fold, so each participant was tested exactly once; the folds contained 95 to 110 test ratings.

F1 was the main classification measure. Mean F1 and its sample standard deviation across the five test folds described between-fold variability; comparisons and participant-bootstrap inference used pooled F1 calculated from all held-out predictions. Receiver-operating-characteristic area under the curve (ROC-AUC), average precision, and Brier score described ranking and probability error. Brier score was the mean squared difference between predicted probability and binary outcome \citep{Brier1950}; average precision used the non-interpolated implementation in scikit-learn.

Differences in pooled F1 between pairs of models (the reference SSM versus each primary comparison model, and the SSM with subjective feedback versus last-rating persistence; Table~\ref{tab:comparators}) were summarized using 10,000 paired participant-bootstrap samples. Each sample drew 22 participants with replacement and retained both sessions and all held-out ratings from each selected person, including repeated copies when a person was drawn more than once. Within each sample, F1 was recomputed for both models from pooled confusion counts on the same resampled ratings, and the 2.5th and 97.5th percentiles of the paired differences formed the 95\% interval. Models were not refitted within samples; the intervals were conditional on the fixed cross-validation predictions. Numerical conventions are given in Table~\ref{tab:model-settings}.

\subsection{Comparison models}\label{sec:comparators}
Table~\ref{tab:comparators} lists the models compared with the reference SSM, their inputs, and the question each comparison addresses. Models with a logistic classifier used the same preprocessing and logistic settings as the reference SSM.

\begin{table*}[t]
\centering
\caption{Models compared in this study. All models were evaluated on the same 504 held-out assessments and folds. Subsequent SSS: whether any SSS rating during assembly after initialization was available to the model.}
\label{tab:comparators}
\small
\begin{tabular}{>{\raggedright\arraybackslash}p{0.17\textwidth}>{\raggedright\arraybackslash}p{0.33\textwidth}>{\raggedright\arraybackslash}p{0.10\textwidth}>{\raggedright\arraybackslash}p{0.28\textwidth}}
\toprule
Model & Inputs and setup & Subsequent SSS & Question addressed \\
\midrule
\multicolumn{4}{l}{\textit{Primary analysis}}\\
Reference SSM & $\mathbf{o}_k$, $c_k$, starting SSS reference, $d$, $t_k$; Eqs.~\eqref{eq:ssm}--\eqref{eq:classification} & No & Main model \\
Always elevated & None; always predicts SSS~$\geq4$ & No & F1 obtainable without any information \\
Context only & Logistic regression on $[d,t_k,dt_k]$; no ocular data, no starting SSS & No & Can session and time on task alone predict sleepiness? \\
SSM without ocular inputs & Starting SSS reference, $d$, $t_k$; transition $x_k=f(x_{k-1})$ without $c_k$; no ocular estimate or update & No & Do eye data add information beyond the starting SSS and context? \\
Observed-only supervision & As reference SSM, but trained without interpolated targets & No & Sensitivity to interpolated training targets \\
\midrule
\multicolumn{4}{l}{\textit{Secondary analysis}}\\
SSM with subjective feedback & As reference SSM; the 1st, 5th and 9th assessments are disclosed after scoring and reset the state and a probability offset & Yes & Value of occasional self-reports \\
Last-rating persistence & Starting SSS reference and the same disclosed ratings; predicts elevated sleepiness if the last available rating is $\geq4$ & Yes & Does the SSM add anything to the disclosed ratings themselves? \\
\bottomrule
\end{tabular}
\end{table*}

The \emph{always elevated} rule gives the F1 obtained by labeling every assessment as elevated sleepiness. The \emph{context-only} model shows how much of the outcome is predictable from the protocol alone, since the SSM classifier also receives this information. The \emph{SSM without ocular inputs} retains the starting SSS reference, the training targets, the Extra Trees transition and the contextual classifier, but removes all eye data: the transition uses only the preceding state, and no ocular estimate or update is applied. It separates the contribution of the ocular measurements from that of the starting SSS reference and the temporal context.

The \emph{observed-only supervision} model is a sensitivity analysis of the interpolated training targets. It retains the same sequence steps, folds and architecture, but uses only observed ratings and initialization values as continuous training targets. The target mean and standard deviation are recalculated from these values, the ocular regression excludes intermediate steps, and the transition is fitted only on consecutive pairs in which both steps have an observed target. Intermediate states are still predicted during both training-sequence filtering and test inference, and the classifier continues to use SSS ratings during assembly only. Its comparison with the reference SSM was exploratory.

\subsection{Secondary analysis: incorporating occasional self-reports}
A secondary offline analysis tested the value of occasional subjective feedback. The first, fifth, and ninth available assembly assessments in each sequence were revealed after their predictions had been scored, approximately 20 minutes apart. Shortened sequences could provide fewer than three feedback occasions. Each disclosed rating was used only for subsequent predictions, in two ways.

First, the state for subsequent predictions was reset to the disclosed rating $r_q$, i.e.\ to $(r_q-\mu_{\mathrm{tr}})/\sigma_{\mathrm{tr}}$, with variance reset to $P_0$. Second, the rating updated a session-specific probability offset. The classifier is fitted on the training population and may be systematically biased for an individual, for example for a person who consistently reports higher SSS values than their ocular measurements suggest. A constant offset $\delta$ added to the logit corrects such a bias. This is the standard recalibration of the intercept (``recalibration-in-the-large'') used to adapt a logistic prediction model to a new population \citep{JanssenEtAl2008}; here it is applied per session and re-estimated at each disclosure. Let $\mathcal{F}_q$ contain the assessments disclosed in that participant-session through occasion $q$. For each assessment $j$, $y_j$ is its binary SSS outcome and $b_j$ is its stored population-classifier logit before any personal offset. The offset and subsequent probabilities were
\begin{equation}
\begin{gathered}
L_q(\delta)=\tfrac{1}{|\mathcal{F}_q|}\sum_{j\in\mathcal{F}_q}
\bigl[\log\{1+\exp(b_j+\delta)\}-y_j(b_j+\delta)\bigr],\\
\widehat{\delta}_q=\arg\min_{\delta\in[-6,6]}\{L_q(\delta)+0.1\delta^2\},\\
p_k^{\mathrm{feedback}}=\frac{1}{1+\exp\{-(\ell_k+\widehat{\delta}_q)\}},\\
k\text{ after occasion }q.
\end{gathered}
\label{eq:feedback-offset}
\end{equation}
Here, $L_q(\delta)$ is the mean binary cross-entropy of the disclosed ratings. The quadratic penalty acts as a zero-mean Gaussian prior on $\delta$: it keeps the offset close to the population model when only one or two ratings are available. The offset is zero before feedback; Table~\ref{tab:model-settings} specifies its numerical optimization. Feedback changes the running state and probability offset while leaving the trained model components fixed.

The SSM with subjective feedback was compared with \emph{last-rating persistence} (Table~\ref{tab:comparators}), a fixed rule that receives the same starting SSS reference and the same disclosed ratings. At each prediction, it carries forward the last available SSS value and classifies sleepiness as elevated when that value is at least~4, consistent with the outcome definition. Each disclosed rating replaces the previous value only after its own prediction has been scored. The last available SSS value, before thresholding, supplied the ranking score for ROC-AUC; no calibrated probability was assigned. The same paired participant-bootstrap procedure compared its pooled F1 with that of the SSM with subjective feedback. All SSS assessments were collected during the experiment; selective disclosure was simulated afterwards, so the burden and behavioral effects of collecting fewer ratings were not tested.

\paragraph{Software and analysis materials.}
Analyses used Python~3.11.13, NumPy~2.4.6, pandas~3.0.2, SciPy~1.17.1, scikit-learn~1.8.0 and joblib~1.5.3. The processed feature table is deposited at \url{https://huggingface.co/datasets/fhi/eye-tracking-assembly-fatigue-ssm}; the trained estimators and model implementation are deposited at \url{https://huggingface.co/fhi/eye-tracking-assembly-fatigue-ssm}. The accompanying evaluation code is available at \url{https://github.com/fraunhofer-italia/eye-tracking-assembly-fatigue-ssm}. Numerical reproduction starts from the released \path{dataset_eyetracking_5min.csv}. Because of their size, the original raw eye-tracking recordings and the questionnaire source files are available from the authors on request. Predictor definitions are specified in this Methods section, numerical settings in Appendix~\ref{app:settings}, and the test-fold assignments in the evaluation code.

A final offline SSM was additionally fitted to all 22 participants across 44 sessions using the same 150-s/300-s reference configuration and training procedure. This fitted SSM, including preprocessing and classification components, was exported as \path{reference_all_participants.joblib} for inference and is included in the Hugging Face model repository alongside the five cross-validation models. The performance estimates reported here come exclusively from the held-out folds; the final all-participant fit has not been independently evaluated.

\section{Results}\label{sec:results}

The 504 evaluated ratings comprised 252 morning and 252 afternoon ratings, of which 208 (41.3\%) had an SSS rating of at least~4 (elevated sleepiness). Of the 528 planned ratings (twelve per session), 24 were missing from five sessions, so the number of evaluated ratings per session ranged from five to twelve.

\subsection{Performance on held-out participants}
The reference SSM achieved pooled F1 of 0.713, ROC-AUC of 0.787, average precision of 0.726, and Brier score of 0.188 (Table~\ref{tab:primary-results}). Mean F1 across the five participant-wise test folds was 0.702 (SD~0.072). Accuracy was 0.754, precision was 0.688, recall was 0.740, and specificity was 0.764. Fold F1 ranged from 0.576 to 0.753; the proportion of elevated-sleepiness ratings ranged from 25.3\% to 55.1\% across the test folds.

The comparison models are described in Table~\ref{tab:comparators}. The always-elevated rule had F1 of 0.584. The context-only model achieved F1 of 0.660, 0.053 lower than the reference SSM (Table~\ref{tab:primary-results}; participant-bootstrap 95\% interval of the difference [$-0.147$, 0.044]). This interval was wide, reflecting the variability between the 22 resampled participants, and included zero, so the improvement over protocol context could not be confirmed with sufficient precision. The SSM without ocular inputs, which retained the starting SSS reference, temporal transition and context, achieved pooled F1 of 0.659, 0.054 lower than the reference SSM (participant-bootstrap 95\% interval of the difference [$-0.160$, 0.050]). The benefit of ocular inputs over a model with the same starting SSS reference was therefore of similar size and similarly uncertain.

\begin{table*}[t]
\centering
\caption{Performance on the same 504 held-out SSS ratings. $\Delta$F1 is the paired difference in pooled F1 (row model minus comparator) with its participant-bootstrap 95\% interval. The secondary analysis used the reference SSM and selectively revealed subsequent SSS ratings after prediction.}
\label{tab:primary-results}
\small
\setlength{\tabcolsep}{4pt}
\begin{tabular}{@{}llcccccc@{}}
\toprule
Model & Comparator & Fold F1 & Pooled & $\Delta$F1 & ROC & AP & Brier \\
 & & mean (SD) & F1 & [95\% CI] & AUC & & \\
\midrule
\multicolumn{8}{@{}l}{\textit{Primary analysis}} \\
Reference SSM & -- & 0.702 (0.072) & 0.713 & -- & 0.787 & 0.726 & 0.188 \\
Always elevated & -- & 0.574 (0.114) & 0.584 & -- & -- & -- & -- \\
Context only & Reference SSM & 0.650 (0.096) & 0.660 & $-0.053$ [$-0.147$, 0.044] & 0.750 & 0.623 & 0.203 \\
SSM without ocular inputs & Reference SSM & 0.650 (0.099) & 0.659 & $-0.054$ [$-0.160$, 0.050] & 0.752 & 0.643 & 0.206 \\
Observed-only supervision & Reference SSM & 0.713 (0.068) & 0.724 & 0.011 [0.002, 0.024] & 0.787 & 0.727 & 0.188 \\
\midrule
\multicolumn{8}{@{}l}{\textit{Secondary analysis}} \\
SSM with subjective feedback & Reference SSM & 0.802 (0.105) & 0.817 & 0.104 [0.017, 0.212] & 0.894 & 0.828 & 0.123 \\
Last-rating persistence & SSM with feedback & 0.806 (0.107) & 0.819 & 0.002 [$-0.033$, 0.039] & 0.919 & 0.846 & -- \\
\bottomrule
\end{tabular}

\smallskip
{\raggedright\footnotesize AP: average precision. Lower Brier score indicates lower squared probability error. The always-elevated rule is not assigned ranking or probability metrics. Last-rating persistence uses the last available SSS value as its ranking score for ROC-AUC and AP; it produces no probability, so no Brier score is reported.\par}
\end{table*}

\subsection{Sensitivity to interpolated training targets}
For training, the intermediate steps received SSS targets interpolated between neighboring ratings. To check whether this choice affected the results, the continuous components were refitted using observed ratings only (observed-only supervision, Table~\ref{tab:comparators}). Pooled F1 increased slightly, from 0.713 to 0.724 (paired difference 0.011, 95\% interval [0.002, 0.024]), while ROC-AUC (0.787) and Brier score (0.188) were unchanged. Interpolated targets therefore did not improve prediction, although the difference was small. The reference SSM was kept unchanged, because replacing it on the basis of the same test results would have biased the evaluation.

\subsection{Contribution of individual geometry measures}\label{sec:per-measure}
An exploratory analysis examined the contribution of each geometry measure to the reference SSM. Each measure was removed in turn from the ocular regression, and the model was refitted and evaluated with the same folds and paired participant bootstrap; the standardized Ridge coefficients of the full model were also compared across the five training folds. Removing the left aperture mean produced the largest decrease, from pooled F1 0.713 to 0.656 (ROC-AUC from 0.787 to 0.752; paired difference 0.057, 95\% interval [$-0.038$, 0.154]). Its coefficient was the largest and was negative in all folds (mean $-0.91$), so that lower eyelid opening corresponded to higher SSS. Removing any other measure changed pooled F1 by at most 0.020, and no single-measure difference had an interval excluding zero. The right aperture mean received a positive coefficient (mean 0.57), although on its own it was, like the left aperture mean, negatively associated with SSS; given the high correlation between the two eyes ($r=0.83$), this sign arises from their joint use in the regression and does not indicate an opposite effect. Vergence mean and eye-angle variability made small contributions (pooled F1 0.693 and 0.696 without them), whereas the two aperture standard deviations and the vergence standard deviation contributed little or nothing (0.707--0.713). The ocular estimate therefore relied mainly on eyelid aperture.

\subsection{Secondary analysis: SSM with subjective feedback}
Updating the running state and probability offset after selected SSS assessments increased pooled F1 from 0.713 to 0.817. The difference was 0.104, with a participant-bootstrap 95\% interval of [0.017, 0.212]. ROC-AUC increased from 0.787 to 0.894, and Brier score decreased from 0.188 to 0.123. The feedback schedule disclosed 128 SSS ratings across the 44 sequences, with two feedback occasions in four sequences with fewer available ratings and three in the remaining sequences. Each disclosed rating was used only after its own prediction had been scored. Last-rating persistence, which carried forward the most recently available rating under the same disclosure schedule, achieved pooled F1 of 0.819, accuracy of 0.853, and ROC-AUC of 0.919 on the same 504 endpoints. Accuracy of the SSM with subjective feedback was 0.847. The paired difference in pooled F1 (SSM with subjective feedback minus last-rating persistence) was $-0.002$, with a participant-bootstrap 95\% interval of [$-0.039$, 0.033]. The SSM with subjective feedback and last-rating persistence therefore performed comparably, and with these data the gain from feedback cannot be separated from the information carried by the revealed ratings themselves.

\section{Discussion}

This study examines whether the SSM can estimate repeated self-reported sleepiness during manual assembly for participants excluded from training. The model combines ocular measurements with the preceding state estimate and known protocol context. It achieved pooled F1~0.713 after initialization, and 0.817 when occasional subsequent ratings were selectively disclosed. These findings concern prediction of an SSS-defined outcome under an offline laboratory protocol; they do not demonstrate a comprehensive assessment of fatigue or improved occupational safety.

\subsection{Role of ocular measurements in fatigue estimation}
The recursive formulation was motivated by the hypothesis that an estimate of present fatigue benefits from both recent state history and current eye measurements. The results point in this direction, although with 22 participants the advantage over simpler alternatives could not be confirmed with sufficient precision. The current ocular and temporal estimates are complementary statistical inputs to one estimator. Their weights do not identify separate cognitive processes, and the residual variances used in weighting are not validated measures of a worker's physiological uncertainty.

Protocol context alone was informative, and adding ocular and initialization information improved prediction. The SSM exceeded by a similar margin the SSM without ocular inputs, which received the same starting SSS reference and temporal context, suggesting that the gain is attributable to the ocular measurements. With 22 participants and marked between-participant variability, the bootstrap intervals for both differences included zero, and larger samples are needed to confirm them. Pooling across participants was feasible because each sequence started from the participant's own SSS reference and the ocular inputs were expressed relative to the participant's own reference recordings, so the shared model mainly had to describe changes rather than individual levels; nevertheless, accuracy varied considerably between participants. Within the ocular estimate, the per-measure analysis indicated that the model relied mainly on eyelid aperture, with small contributions from vergence and eye-angle variability; the seven geometry measures therefore act largely as an aperture-based measurement. In the sensitivity analysis, training on observed ratings only performed slightly better, suggesting that interpolated targets could be omitted in future versions of the model, after confirmation in an independent validation.

Occasional subjective feedback was informative: updating the state and a session-level probability offset improved prediction relative to the reference SSM. Last-rating persistence, which carries forward the most recently available rating, performed comparably, consistent with self-reported sleepiness changing slowly between assessments. The added value of ocular estimates could therefore emerge in longer sessions or with sparser feedback, when the last rating becomes outdated. Moreover, the study collected all five-minute assessments and simulated selective disclosure afterwards. It did not test whether fewer interruptions would change sleepiness, operator behavior, acceptance, or prediction performance.

\subsection{Limitations and reproducibility}
Twenty-two participants provide limited precision for differences between models. Participant-wise cross-validation kept each person's data out of model fitting when they were tested, but it does not replace external validation across different workplaces, tasks, schedules, and devices. Morning/afternoon conditions, time on task, and the change-detection activity were not independently manipulated, so their effects cannot be separated. SSS captures subjective sleepiness, one dimension of fatigue; behavioral performance or other independent measures would be needed to establish broader validity. 

Eyelid aperture depends on vertical gaze direction. The session references remove constant offsets, and assembly was performed at the same workstation throughout, but gaze-related variation in aperture during the task was not modeled; moreover, the afternoon geometry reference was obtained during a screen-based task, so its offset relative to assembly may differ from that of the morning reference.

The 504 ratings were repeated observations within participants, and uncertainty was therefore summarized by resampling participants. Bootstrap intervals were conditional on the existing cross-validation predictions. The predictor set and window length could not be verified as independent of prior exploration of this cohort. The reference window and update interval were not selected within a nested validation scheme, and the analysis was aligned retrospectively to known SSS assessment times. These results therefore do not show that the model would perform similarly in continuous real-time use or without the initial reference recording and starting SSS rating.

The analysis was performed on the processed feature table, which allows verification of model fitting, normalization references and endpoint counts; the original recordings, needed to reconstruct feature extraction, are available on request. Initial reference intervals varied in duration, and one sequence used an SSS rating during assembly for initialization. These differences in available starting information limit claims of identical initialization conditions or prospective deployment for every sequence.

Future work should prioritize external validation, consistent reference-collection procedures, evaluation against independent behavioral outcomes, and prospective testing of the burden and benefit of sparse feedback. For use in human--robot collaboration, a closed-loop study should also assess the consequences of missed detections and false alarms and the acceptability of reference recordings and subjective feedback. On the methodological side, the present discriminative formulation could later be compared with a generative measurement model that maps the state to the seven ocular measures.

\section{Conclusion}
This study developed a state-space model for estimating fatigue, measured as self-reported sleepiness on the SSS, from wearable eye tracking during repetitive manual assembly. The model combined measurements of eyelid closure, eye opening and eye orientation with a single sleepiness rating at the start of each session and with information on time of day and time on task. In evaluation on participants whose data were not used for training, it achieved a pooled F1 of 0.713 and a ROC-AUC of 0.787. The model with eye-tracking data scored higher both than a model using only time of day and time on task and than the same model without eye-tracking data, which still received the starting rating. With 22 participants, however, these advantages could not be estimated precisely, and validation in larger samples is needed to confirm them. Consistent with previous research on eyelid closure, eyelid aperture was the main ocular contributor to predicting subjective sleepiness.

Providing the model with occasional sleepiness ratings during the task, in addition to the starting rating, improved its predictions substantially without refitting the model. Carrying forward the most recent rating performed comparably well, however, indicating that in this protocol the gain came mainly from the ratings themselves; the added value of eye tracking may become clearer over longer sessions or with less frequent ratings. Taken together, these findings support a practical framework in which a population model provides an initial estimate for a new operator and occasional self-reports refine it. Together with the released dataset and code, they provide a reproducible basis for larger independent studies and for testing fatigue-aware assistance in human--robot collaboration.

\bibliographystyle{plainnat}
\bibliography{fraunhofer_references}
\appendix
\setcounter{table}{0}
\renewcommand{\thetable}{A.\arabic{table}}
\makeatletter
\twocolumn[{%
  \renewenvironment{table*}[1][]{\par\def\@captype{table}}{\par}%
  \section{Numerical settings}\label{app:settings}
  Table~\ref{tab:model-settings} lists the numerical settings needed to reproduce the reference SSM, the evaluation procedure and the feedback extension.
  \begin{table*}[t]
\centering
\caption{Numerical settings of the reference SSM, evaluation procedure and feedback extension. Preprocessing statistics and fitted parameters were estimated within each training fold.}
\label{tab:model-settings}
\small
\begin{tabular}{>{\raggedright\arraybackslash}p{0.25\textwidth}>{\raggedright\arraybackslash}p{0.67\textwidth}}
\toprule
Component & Setting \\
\midrule
Temporal representation & 150-s ocular window; 300-s nominal state interval; 10-Hz resampling \\
Ocular summaries & Duplicate timestamps averaged; time-indexed linear interpolation fills at most the first five missing bins of each interior gap; remaining bins stay missing; window means and sample standard deviations (divisor $n-1$) use finite bins \\
Closure coverage & Morning reference aperture $>0.01$~mm; at least one eye with 30~s of valid bins; usable bins cover at least 25\% of the reference period; window closure requires at least 50\% temporal coverage \\
Geometry validity & Log-ratios add 0.001 to current and reference values; non-finite geometry values and log-ratios with a negative current or reference standard deviation are missing \\
Missing predictors & Feature-wise training median; entirely missing training features retained and filled with zero \\
Scaling & Ridge geometry inputs and logistic inputs centered and scaled separately using training population standard deviations; constant features have scale one; Extra Trees inputs not scaled \\
Target scaling & Mean and population standard deviation of all training targets, including initialization and interpolated intermediate-step values; non-finite or smaller-than-$10^{-9}$ standard deviation replaced by one \\
Ridge regression & Squared-error fit with L2 penalty $\alpha=1$ and an intercept; solver \texttt{auto}, tolerance $10^{-4}$ \\
Extra Trees regression & 200 trees; maximum depth 4; minimum leaf size 5; minimum split size 2; both inputs available per split; squared-error criterion; no bootstrapping; zero minimum impurity decrease and post-pruning penalty \\
Initial state variance & $P_0=10^{-4}$, also used after a feedback state reset \\
Residual variances & Population training-residual variance plus $10^{-4}$ for each of $Q$ and $R$ \\
Logistic regression & L2 regularization with $C=1$; intercept fitted with scaling 1; class weights $N/(2N_c)$ for $N$ observed training endpoints and $N_c$ in class $c$; \texttt{liblinear}; tolerance $10^{-4}$; maximum 1,000 iterations \\
Decision boundaries & Observed outcome SSS~$\geq4$; predicted class positive when probability is at least 0.5 \\
Intermediate states & For interval duration $\Delta t$, use $n=\max\{1,\lfloor\Delta t/300+0.5\rfloor\}$ steps; request $n-1$ interior points backward from the later assessment at 300-s spacing; select nearest valid candidate strictly inside the interval; ties use first chronological candidate; duplicate selections retained once \\
Bootstrap conventions & 10,000 paired samples; NumPy \texttt{default\_rng(42)}; participant IDs ordered as strings; linear percentile interpolation; F1 set to zero if $2\mathrm{TP}+\mathrm{FP}+\mathrm{FN}=0$ \\
Feedback offset & Mean cross-entropy plus $0.1\delta^2$; $\delta\in[-6,6]$; revealed assessments first, fifth and ninth within each sequence \\
Feedback optimization & Probabilities clipped to $[10^{-9},1-10^{-9}]$ before logit conversion; offset starts at zero at each fit; at most 70 Newton updates; clip offset to $[-6,6]$ after each update; curvature floor $10^{-8}$; stop when offset change is $<10^{-10}$ \\
Randomness and execution & Seed 42 for Extra Trees, logistic regression and bootstrap sampling; one Extra Trees worker \\
\bottomrule
\end{tabular}
\end{table*}

}]
\makeatother
\end{document}